\documentclass[letterpaper]{article} 
\usepackage{aaai2027} 
\usepackage[hyphens]{url} 
\usepackage{graphicx} 
\usepackage{natbib} 
\usepackage{caption} 
\usepackage{amsmath}
\usepackage{amssymb}
\usepackage{booktabs}
\usepackage{makecell}
\usepackage{multirow}

\title{Quantize Dynamics, Not States: Tangent-Preserving Quantization\\ for Video Diffusion Transformers}
\author{
    Bo-Wen Zhang\textsuperscript{\rm 1},
    Yifan Cui\textsuperscript{\rm 1},
    Xiaobin Zhu\textsuperscript{\rm 1}\corresponding,
    Shuo Huang\textsuperscript{\rm 2},
    Jihong Zhang\textsuperscript{\rm 2},
    Xu-Cheng Yin\textsuperscript{\rm 1}
}
\affiliations{
    \textsuperscript{\rm 1}University of Science and Technology Beijing\\
    \textsuperscript{\rm 2}Tencent Hunyuan AI Data\\
    \{bowenzhang, zhuxiaobin, xuchengyin\}@ustb.edu.cn, yifan.cui@xs.ustb.edu.cn\\
    \{shuoshuang, jihongzhang\}@tencent.com
}

\begin{document}

\maketitle

\begin{abstract}
Post-training quantization for video diffusion Transformers remains largely state-centric, calibrating low-bit models to match full-precision weights, activations, or denoising outputs at sampled states. Yet state fidelity does not guarantee dynamic fidelity: small pointwise errors may fluctuate across frames, corrupting denoising-response evolution and causing flicker, motion drift, and scene inconsistency. This mismatch is structural, because sampling updates propagate frame-wise response differences into subsequent latent dynamics. We propose \textbf{TangentQuant}, a two-stage framework built on a simple principle: \emph{quantize dynamics, not states alone}. It preserves discrete temporal tangents, defined as adjacent-frame differences in full-model denoising responses. Tangent Lattice Construction calibrates scales with a joint state-and-tangent objective, making motion-sensitive variations representable before rounding. Denoising-Guided Projection then fixes the grid and applies AdaRound-style weight rounding with full-DiT output reconstruction. Across Open-Sora 1.0 and 2.0, TangentQuant consistently improves generation quality, temporal consistency, and FP16 fidelity. Under W4A4 on Open-Sora 1.0, it lowers FVD-to-FP16 by 6.6\% and raises VBench Overall Consistency by 15.5\% over the strongest baseline, while retaining FP16-like motion and low-bit efficiency. These results establish temporal response preservation as a key objective beyond isolated-state reconstruction.
\end{abstract}

\begin{links}
  \link{Code}{https://github.com/prir-data4ai/TangentQuant}
\end{links}

\section{Introduction}

\begin{figure*}[t]
    \centering
    \includegraphics[width=\textwidth]{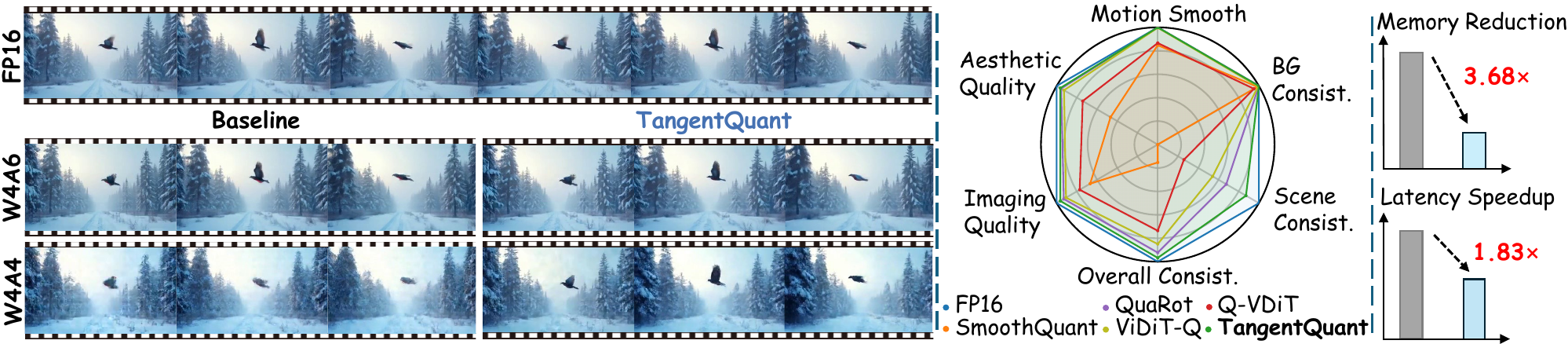}
    \caption{
        TangentQuant preserves dynamics, not just states.
        By retaining adjacent-frame response tangents, it restores FP16-like video fidelity and temporal consistency under aggressive W4A6/W4A4 quantization, while preserving low-bit efficiency.
    }
    \label{fig:teaser}
\end{figure*}

Video diffusion Transformers have substantially advanced high-fidelity video generation by scaling denoising networks over long spatiotemporal token sequences~\citep{ho2022videodiffusion,peebles2023scalable,ma2024latte}. Their deployment, however, remains costly: generating a video requires repeatedly processing many spatial and temporal tokens over numerous denoising steps. Post-training quantization (PTQ) offers a practical route to efficient inference by reducing memory traffic and computation without full-model retraining. Yet video generation imposes a stricter notion of quantization fidelity. A low-bit model may preserve recognizable content in individual frames while corrupting how that content evolves, producing flickering textures, motion drift, and inconsistent scene dynamics. As illustrated in Figure~\ref{fig:teaser}, accurate states alone are not sufficient for coherent low-bit video generation.

Most PTQ methods remain fundamentally state-centric. They calibrate quantized weights, activations, intermediate features, or model outputs to match their full-precision counterparts at sampled inputs~\citep{xiao2023smoothquant,ashkboos2024quarot,nagel2020up}. Diffusion-specific methods further account for timestep-dependent distributions and sensitivities, while recent video diffusion quantization approaches incorporate temporal correction, distillation, or sensitivity cues~\citep{li2023qdiffusion,zhao2025viditq,feng2025qvdit}. Nevertheless, their primary objectives still measure pointwise reconstruction: it measures whether individual responses are close, but not whether their changes across frames are preserved. This distinction is critical: Consider two quantized models with comparable pointwise errors. If one introduces nearly the same error in every frame, it mainly causes a shared response shift. If the other produces errors that alternate across adjacent frames, it can induce severe flicker despite having a similar reconstruction-error magnitude. State fidelity therefore does not guarantee dynamic fidelity.

We refer to this failure as the \emph{state--dynamics mismatch}: a low-bit model can be locally accurate but dynamically wrong. The mismatch is inherent to video diffusion sampling, where adjacent-frame differences in denoising responses directly affect the inter-frame latent evolution at the next sampling step. Quantization may therefore preserve individual responses while injecting temporally varying errors that propagate throughout denoising. To capture this missing structure, we define \emph{discrete temporal tangents} as adjacent-frame differences in full-model denoising responses. This leads to our central principle: \emph{quantize dynamics, not states alone}.

Based on this principle, we propose \textbf{TangentQuant}, a two-stage PTQ framework for video diffusion Transformers. First, \emph{Tangent Lattice Construction} (TLC) calibrates quantization scales with a joint state-and-tangent objective. Because scales determine the range and resolution of the low-bit grid, TLC allows output-space temporal dynamics to guide which motion-sensitive variations remain representable before adaptive rounding. Second, \emph{Denoising-Guided Projection} (DGP) freezes the calibrated scales and optimizes AdaRound-style rounding variables through full-DiT output reconstruction. These two stages address complementary aspects of quantization: scale calibration preserves temporal representability, whereas adaptive rounding recovers denoising fidelity. TangentQuant requires no architectural modification, mixed-precision search, or full-model finetuning. 

We evaluate TangentQuant under W4A16, W4A6, and W4A4 on Open-Sora 1.0, and under W4A6 and W4A4 on Open-Sora 2.0. Across both variants, TangentQuant consistently improves generation quality, temporal consistency, and FP16 fidelity over strong PTQ baselines. Under W4A4 on Open-Sora 1.0, it reduces FVD-to-FP16 by 6.6\% and improves VBench Overall Consistency by 15.5\% over the strongest baseline. Response-space analyses further show lower temporal-difference errors while retaining FP16-like tangent magnitudes, confirming that the consistency gains arise from preserving dynamics rather than suppressing motion. These improvements retain the practical efficiency benefits of low-bit inference.

Our contributions are summarized as follows:
\begin{itemize}
    \item We identify the \emph{state--dynamics mismatch} in video diffusion PTQ, revealing that pointwise state fidelity can coexist with distorted frame-wise evolution.

    \item We formulate video diffusion quantization as joint state and \emph{discrete temporal-tangent preservation}, and introduce TangentQuant to separate tangent-aware scale calibration from full-DiT-guided adaptive rounding.

    \item We demonstrate consistent gains across two Open-Sora variants and multiple low-bit settings. Detailed analyses verify improved temporal fidelity without motion suppression, while preserving practical low-bit efficiency.
\end{itemize}
\section{Related Work}

\noindent\textbf{Reconstruction-centric PTQ.}
Post-training quantization (PTQ) maps full-precision weights and activations to low-bit representations without full-model retraining. Methods such as GPTQ, AWQ, and AdaRound improve weight quantization through second-order reconstruction, activation-aware protection, or learnable rounding, while subsequent studies refine quantization grids, objectives, and error compensation~\citep{frantar2022gptq,lin2023awq,nagel2020up,zhang2024leanquant,kim2025guidedquant,malinovskii2024higgs,zhang2024lqer,zhao2024aser}. Complementary approaches, including SmoothQuant and QuaRot, mitigate activation outliers and distribution imbalance through smoothing, clipping, equivalent transformations, or rotations~\citep{xiao2023smoothquant,shao2023omniquant,ashkboos2024quarot,liu2024spinquant,lin2024duquant,yi2024rrs}. Despite their different mechanisms, these methods predominantly measure fidelity by reconstructing parameters, activations, or outputs at sampled inputs. Such pointwise objectives cannot distinguish temporally shared errors from frame-varying errors, although the latter are substantially more harmful to video coherence.

\noindent\textbf{Diffusion and DiT quantization.}
Diffusion models exhibit timestep-dependent activation distributions, output ranges, and sensitivities because the denoising network is evaluated throughout sampling. Q-Diffusion and related methods address these variations through timestep-aware calibration, temporal feature maintenance, selective finetuning, timestep--channel adaptation, distribution fitting, and outlier treatment~\citep{li2023qdiffusion,huang2024tfmqdm,wang2024quest,huang2024tcaqdm,ryu2025dgq,lee2025dmq}. Diffusion Transformers introduce further challenges from token interactions, channel imbalance, and layer-wise sensitivity. PTQ4DiT, Q-DiT, VQ4DiT, SVDQuant, and ViDiT-Q tackle them through salience calibration, adaptive granularity, vector quantization, low-rank outlier absorption, or sensitivity-aware precision assignment~\citep{wu2024ptq4dit,chen2025qdit,deng2024vq4dit,li2024svdquant,zhao2025viditq}. These methods make diffusion quantization increasingly timestep-, distribution-, and architecture-aware, but still primarily reconstruct individual denoising states or intermediate representations rather than evolution across frames.

\noindent\textbf{Video diffusion quantization.}
Video diffusion models impose an additional requirement beyond frame-level plausibility: low-bit predictions must remain temporally coherent. Recent methods such as QVD, Q-VDiT, DVD-Quant, and AdaTSQ exploit temporal information through feature correction, temporal distillation, sensitivity estimation, quantization-grid refinement, rotated activation quantization, or dynamic precision allocation~\citep{tian2024qvd,feng2025qvdit,li2025dvdquant,zhang2026adatsq}. System-oriented approaches further combine quantization with caching or attention sparsification to reduce generation cost~\citep{wu2025quantcache,yang2025quantsparse}. These studies establish the importance of temporal structure in low-bit video generation. Nevertheless, temporal information is typically used as an auxiliary signal for correction, distillation, scheduling, or bit allocation, while the underlying objective remains centered on state reconstruction.

\noindent\textbf{Our perspective: from temporal cues to temporal targets.}
Existing video PTQ methods use temporal information mainly to guide reconstruction, sensitivity estimation, or precision allocation. TangentQuant instead treats adjacent-frame differences of full-DiT responses as first-class preservation targets and incorporates them directly into scale calibration. Temporal dynamics thus shape the quantization lattice itself, after which adaptive rounding recovers state fidelity.

\section{Method}
\label{sec:method}

\begin{figure*}[t]
    \centering
\includegraphics[width=\textwidth]{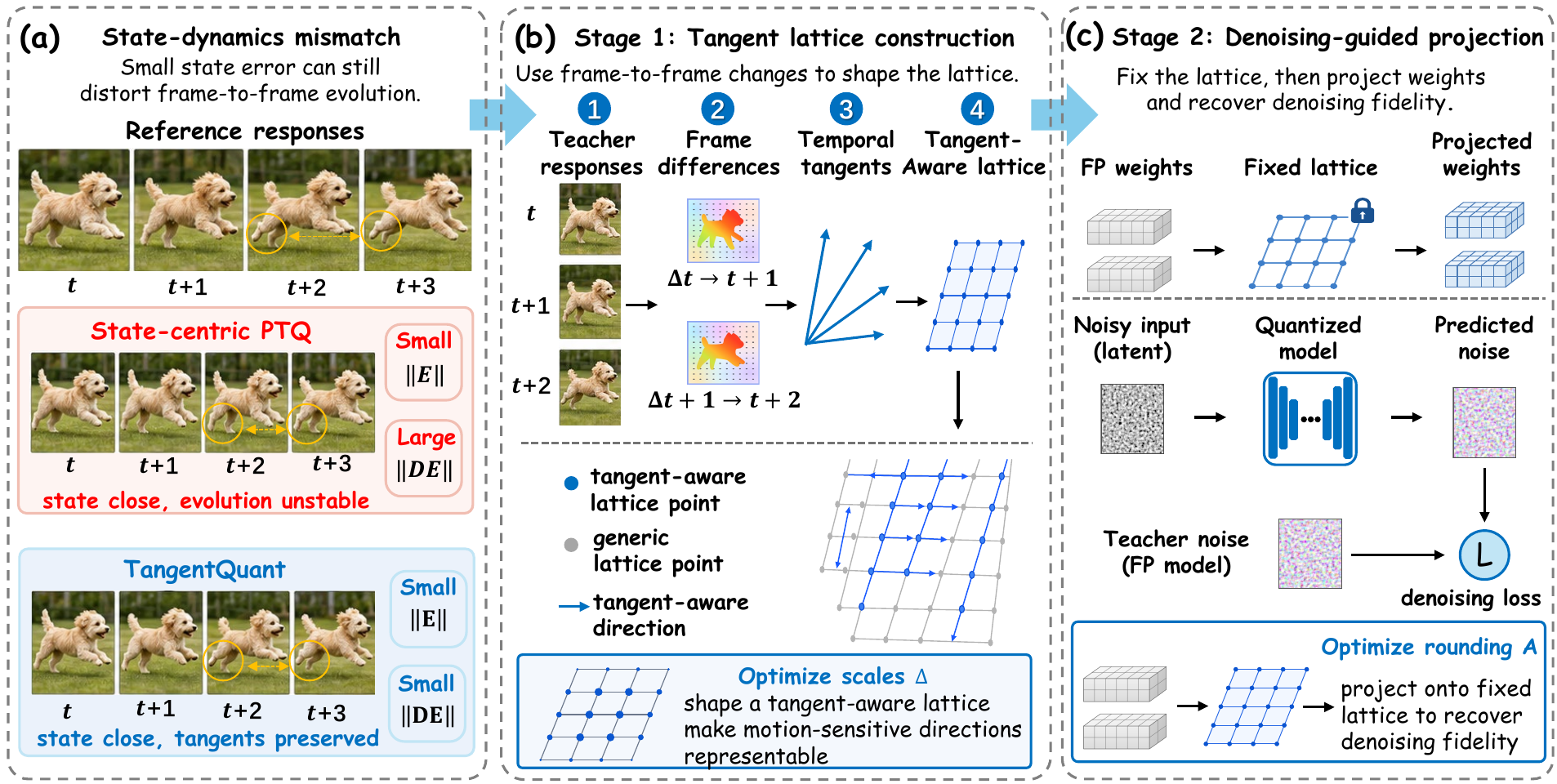}
    \caption{
        Overview of TangentQuant.
        (a) Pointwise PTQ can match individual denoising responses while distorting their adjacent-frame evolution.
        (b) Tangent Lattice Construction calibrates quantization scales with state and temporal-tangent supervision, shaping a lattice that preserves motion-sensitive variations.
        (c) Denoising-Guided Projection fixes the calibrated lattice and optimizes AdaRound-style weight rounding through full-DiT output reconstruction.
    }
    \label{fig:tangentquant_overview}
\end{figure*}

This section develops TangentQuant from the state--dynamics mismatch. We first show how adjacent-frame response errors enter video diffusion sampling, and then introduce a two-stage procedure that separates tangent-aware scale calibration from denoising-guided weight rounding, as illustrated in Figure~\ref{fig:tangentquant_overview}.

\subsection{Preliminaries}
\label{sec:preliminaries}

\noindent\textbf{Video diffusion sampling.}
Given a noisy video latent $\mathbf{z}_t$, denoising timestep $t$, and text condition $\mathbf{c}$, a full-precision video diffusion Transformer predicts
\begin{equation}
    \mathbf{Y}_t
    =
    f_{\theta}(\mathbf{z}_t,t,\mathbf{c}),
    \label{eq:denoising_response}
\end{equation}
where $\mathbf{Y}_t$ denotes the full-DiT denoising response. For a deterministic DDIM sampler~\citep{song2021denoising}, the latent update can be written as
\begin{equation}
    \mathbf{z}_{t-1}
    =
    d_t\mathbf{z}_t
    +
    c_t\mathbf{Y}_t,
    \label{eq:linear_ddim}
\end{equation}
where $d_t$ and $c_t$ are determined by the noise schedule. The denoising response therefore affects not only the current prediction, but also the latent passed to subsequent steps.

\noindent\textbf{Low-bit quantization.}
For a floating-point tensor $\mathbf{v}$ and bit-width $b$, uniform affine quantization is defined as~\citep{jacob2018quantization,nagel2020up}
\begin{equation}
\begin{gathered}
    \bar{\mathbf{v}}
    =
    \mathrm{clip}
    \left(
        \mathrm{round}\left(\frac{\mathbf{v}}{s}\right)+z,
        0,
        2^b-1
    \right),
    \\[2pt]
    \hat{\mathbf{v}}
    =
    Q_b(\mathbf{v};s,z)
    =
    s\left(\bar{\mathbf{v}}-z\right).
\end{gathered}
\label{eq:uniform_quant}
\end{equation}
Here, $s$ is the quantization scale, $z$ is the zero-point,
$\bar{\mathbf{v}}$ is the integer representation, and
$\hat{\mathbf{v}}$ is the dequantized tensor.
The scale determines the spacing and dynamic range of the discrete lattice, whereas rounding selects the lattice point assigned to each value.

We focus on post-training weight calibration for video DiT blocks, while activation quantization follows the corresponding baseline pipeline. Let
$\Delta=\{s_l\}_{l=1}^{L}$ denote the weight scales and
$A=\{\alpha_l\}_{l=1}^{L}$ the learnable rounding variables.
For a calibration sample
$\boldsymbol{\xi}=(\mathbf{z}_t,t,\mathbf{c})$,
the full-precision and quantized full-DiT responses are
\begin{equation}
    \mathbf{Y}
    =
    f_{\theta}(\boldsymbol{\xi}),
    \qquad
    \hat{\mathbf{Y}}
    =
    f_{\mathrm{q}}(\boldsymbol{\xi};\Delta,A).
    \label{eq:teacher_student_response}
\end{equation}

\subsection{From State Error to Temporal-Tangent Distortion}
\label{sec:tangent_distortion}

Conventional reconstruction objectives penalize the discrepancy between $\hat{\mathbf{Y}}$ and $\mathbf{Y}$ at individual response elements. They capture the magnitude of quantization error, but not how that error varies across video frames. Two quantized models may therefore have similar state-reconstruction errors but markedly different temporal behavior. An error shared across frames mainly introduces a common response shift, whereas an error that alternates between adjacent frames can produce severe flicker.

To characterize this distinction, we reshape a full-DiT response as
$\mathbf{Y}\in\mathbb{R}^{F\times S}$, where $F$ is the number of frames and $S$ collects the spatial and channel dimensions. We define the finite-difference operator along the frame axis as
\begin{equation}
    (D\mathbf{Y})_f
    =
    \mathbf{Y}_{f+1}-\mathbf{Y}_f,
    \qquad
    f=1,\ldots,F-1.
    \label{eq:temporal_difference}
\end{equation}
The operator $D$ acts only across adjacent video frames and produces
$D\mathbf{Y}\in\mathbb{R}^{(F-1)\times S}$. We use the same frame-wise operator for both latent tensors and denoising responses.

Applying $D$ to the sampling update in Eq.~(\ref{eq:linear_ddim}) gives
\begin{equation}
    D\mathbf{z}_{t-1}
    =
    d_tD\mathbf{z}_t
    +
    c_tD\mathbf{Y}_t.
    \label{eq:tangent_propagation}
\end{equation}
At the same calibration latent $\mathbf{z}_t$, the corresponding quantized one-step update is
$\hat{\mathbf{z}}_{t-1}
=
d_t\mathbf{z}_t+c_t\hat{\mathbf{Y}}_t$.
Subtracting the full-precision update yields
\begin{equation}
    D\hat{\mathbf{z}}_{t-1}
    -
    D\mathbf{z}_{t-1}
    =
    c_t
    \left(
        D\hat{\mathbf{Y}}_t
        -
        D\mathbf{Y}_t
    \right).
    \label{eq:tangent_error_propagation}
\end{equation}
Thus, an error in the adjacent-frame difference of the denoising response directly induces an error in the next-step inter-frame latent evolution. Eq.~(\ref{eq:tangent_error_propagation}) describes the local one-step discrepancy under a shared input; during sampling, the perturbed latent becomes the input to subsequent denoising steps, allowing the error to propagate and accumulate.

We define $\boldsymbol{\tau}=D\mathbf{Y}$ and $\hat{\boldsymbol{\tau}}=D\hat{\mathbf{Y}}$ as the full-precision and quantized \emph{discrete temporal tangents}. Let
$\mathbf{E}=\hat{\mathbf{Y}}-\mathbf{Y}$ denote the state-reconstruction error. By the linearity of $D$, the temporal-tangent distortion is
\begin{equation}
    \mathcal{E}_{\mathrm{tan}}
    =
    \left\|
        \hat{\boldsymbol{\tau}}
        -
        \boldsymbol{\tau}
    \right\|_F^2
    =
    \left\|
        D\mathbf{E}
    \right\|_F^2.
    \label{eq:tangent_distortion}
\end{equation}

State reconstruction constrains response values, whereas temporal-tangent preservation constrains how those responses evolve across frames. A quantized model can therefore be state-wise close but tangent-wise wrong, giving rise to the state--dynamics mismatch.

\subsection{TangentQuant}
\label{sec:tangentquant}

TangentQuant addresses this mismatch through two complementary stages. It first calibrates quantization scales to preserve both response states and temporal tangents, and then optimizes weight rounding on the resulting fixed lattice to recover full-DiT output fidelity.

\subsubsection{Temporal Tangent Preservation}
\label{sec:ttp_objective}

For a calibration set of $N$ response pairs
$\{(\mathbf{Y}_i,\hat{\mathbf{Y}}_i)\}_{i=1}^{N}$,
let
$\mathbf{E}_i=\hat{\mathbf{Y}}_i-\mathbf{Y}_i$.
We define the normalized state and tangent losses as
\begin{equation}
    \begin{aligned}
        \mathcal{L}_{\mathrm{state}}
        &=
        \frac{1}{N M_{\mathrm{state}}}
        \sum_{i=1}^{N}
        \left\|
            \mathbf{E}_i
        \right\|_F^2,
        \\
        \mathcal{L}_{\mathrm{tan}}
        &=
        \frac{1}{N M_{\mathrm{tan}}}
        \sum_{i=1}^{N}
        \left\|
            D\mathbf{E}_i
        \right\|_F^2,
    \end{aligned}
    \label{eq:state_tangent_losses}
\end{equation}
where
$M_{\mathrm{state}}=FS$ and
$M_{\mathrm{tan}}=(F-1)S$.
The temporal-tangent-preservation objective is
\begin{equation}
    \mathcal{L}_{\mathrm{TTP}}
    =
    \mathcal{L}_{\mathrm{state}}
    +
    \lambda_{\mathrm{motion}}
    \mathcal{L}_{\mathrm{tan}}.
    \label{eq:ttp_objective}
\end{equation}

The tangent term is teacher-aligned rather than smoothing-based: it penalizes
$D\hat{\mathbf{Y}}_i-D\mathbf{Y}_i$, not the magnitude of
$D\hat{\mathbf{Y}}_i$ itself. TangentQuant therefore preserves full-precision dynamics rather than suppressing motion. Equivalently,
$\|D\mathbf{E}_i\|_F^2$ is the quadratic form induced by
$D^\top D$, which regularizes frame-wise variation of the quantization error rather than that of the generated response. A frame-shared bias lies in the null space of $D$, whereas rapidly alternating errors incur a large penalty.

\subsubsection{Tangent Lattice Construction (TLC)}
\label{sec:tlc}

The first stage optimizes the scales
$\Delta=\{s_l\}_{l=1}^{L}$
while keeping nearest rounding fixed:
\begin{equation}
    \Delta^{\star}
    =
    \mathop{\mathrm{arg\,min}}_{\Delta}
    \;
    \mathbb{E}_{\boldsymbol{\xi}\sim\mathcal{D}_{\mathrm{cal}}}
    \left[
        \mathcal{L}_{\mathrm{TTP}}(\Delta)
    \right].
    \label{eq:scale_tuning_objective}
\end{equation}
We use the straight-through estimator to back-propagate through the rounding operation.

The scales determine the spacing and dynamic range of the low-bit lattice. Once they are fixed, adaptive rounding can select only among the lattice points already available; it cannot alter the lattice resolution or range. TLC therefore uses full-DiT state and tangent errors to shape the lattice before rounding, biasing its available resolution toward preserving the output variations required for faithful adjacent-frame evolution. In other words, temporal representability must be established before weight projection.

\subsubsection{Denoising-Guided Projection (DGP)}
\label{sec:dgp}

After obtaining $\Delta^\star$, we freeze the scales and optimize the rounding variables
$A=\{\alpha_l\}_{l=1}^{L}$.
Following AdaRound~\citep{nagel2020up}, hard rounding is replaced during optimization by a differentiable relaxation with a binary regularizer $\Omega(A)$. For a calibration sample $\boldsymbol{\xi}$, define the full-DiT residual as
\begin{equation}
    \mathbf{r}_A(\boldsymbol{\xi})
    =
    f_{\mathrm{q}}(\boldsymbol{\xi};\Delta^\star,A)
    -
    f_{\theta}(\boldsymbol{\xi}).
    \label{eq:dgp_residual}
\end{equation}
Denoising-Guided Projection solves
\begin{equation}
    A^{\star}
    =
    \mathop{\mathrm{arg\,min}}_{A}
    \bigl\{
        \mathbb{E}_{\boldsymbol{\xi}\sim\mathcal{D}_{\mathrm{cal}}}
        \bigl[
            \|
                \mathbf{r}_A(\boldsymbol{\xi})
            \|_F^2
        \bigr]
        +
        \lambda_{\mathrm{round}}\Omega(A)
    \bigr\}.
    \label{eq:adaround_objective}
\end{equation}

DGP adopts AdaRound's differentiable rounding relaxation but replaces local layer-wise reconstruction with full-DiT output reconstruction. Because the tangent-aware scales remain fixed, DGP refines only the projection of full-precision weights onto the calibrated lattice. TLC therefore establishes temporal representability, whereas DGP selects the lattice points that best recover denoising fidelity.

In practice, we cache the full-precision teacher responses once, optimize the scales with nearest rounding, and then optimize and harden the rounding variables. The complete procedure and rounding relaxation are provided in the supplementary material.
\section{Experiments}

We evaluate TangentQuant under aggressive low-bit video-generation settings and address four questions:
(1) Does temporal-tangent preservation improve quality and temporal coherence across models and bit-widths?
(2) Does it recover FP16-like dynamics rather than suppressing motion?
(3) Do Tangent Lattice Construction and Denoising-Guided Projection provide complementary gains?
(4) Are these gains retained under practical inference and calibration costs?

\subsection{Experimental Setup}
\label{sec:exp_settings}

\noindent\textbf{Models and baselines.}
We evaluate TangentQuant on Open-Sora 1.0 and Open-Sora 2.0~\citep{zheng2024opensora,peng2025opensora2}. Although from the same family, Open-Sora 1.0 factorizes spatial and temporal attention, whereas Open-Sora 2.0 adopts full 3D attention. This tests whether the gains generalize across spatiotemporal interaction mechanisms. Following Q-VDiT~\citep{feng2025qvdit}, we evaluate W4A6 and W4A4 on both models and additionally report W4A16 on Open-Sora 1.0. Baselines include SmoothQuant~\citep{xiao2023smoothquant}, QuaRot~\citep{ashkboos2024quarot}, ViDiT-Q~\citep{zhao2025viditq}, and Q-VDiT. All methods use identical prompts, seeds, samplers, guidance scales, and model-specific generation settings. All experiments are conducted on a single NVIDIA H800 GPU.

\noindent\textbf{Quantization protocol.}
TangentQuant modifies only weight calibration in video DiT blocks. W4A16 retains FP16 activations, whereas W4A6 and W4A4 use the ViDiT-Q-aligned SmoothQuant+QuaRot pipeline with dynamic per-token asymmetric activation quantization. Each baseline retains its original end-to-end implementation, so the main tables compare complete PTQ pipelines. Controlled ablations isolate the contribution of our calibration design.

\noindent\textbf{Evaluation metrics.}
Following ViDiT-Q~\citep{zhao2025viditq}, we evaluate all eight VBench dimensions~\citep{huang2024vbench}. The main paper reports Imaging Quality, Motion Smoothness, Dynamic Degree, and Overall Consistency, covering visual fidelity, temporal regularity, motion amount, and aggregate consistency. The remaining dimensions are reported in the supplementary document.

We also report FVD-FP16, CLIPSIM, VQA-Aesthetic, and $\Delta$Flow Score on the Open-Sora prompt sets~\citep{liu2024evalcrafter,wu2023dover}. FVD-FP16 and $\Delta$Flow Score measure distributional and motion deviation from FP16, while CLIPSIM and VQA-Aesthetic evaluate semantic alignment and perceptual quality. State-reconstruction error, temporal-difference error, and tangent magnitude ratio directly test TangentQuant's response-space mechanism.

\subsection{Main Results}
\label{sec:main_results}
\begin{table}[t]
\centering
\small
\setlength{\tabcolsep}{2.2pt}
\begin{tabular}{lccccc}
\specialrule{1.2pt}{0pt}{3pt}
Method &
\makecell{Bit-width\\(W/A)} &
\makecell{Imaging\\Quality} &
\makecell{Motion\\Smooth.} &
\makecell{Dynamic\\Degree} &
\makecell{Overall\\Consist.} \\
\midrule
-- & 16/16 & 63.86 & 95.99 & 63.89 & 26.31 \\
\midrule
SmoothQuant  & 4/16 & 36.06 & 92.43 & \textbf{100.00} & 4.52 \\
QuaRot       & 4/16 & 54.53 & 94.29 & 38.89 & \underline{24.40} \\
ViDiT-Q      & 4/16 & 56.23 & 96.38 & 63.18 & 21.38 \\
Q-VDiT       & 4/16 & \underline{59.62} & \underline{96.94} & 65.28 & 19.49 \\
TangentQuant & 4/16 & \textbf{62.13} & \textbf{98.56} & \underline{66.67} & \textbf{25.68} \\
\midrule
SmoothQuant  & 4/6 & 42.67 & 81.38 & \textbf{71.21} & 4.02 \\
QuaRot       & 4/6 & 57.91 & 95.68 & 38.89 & 22.34 \\
ViDiT-Q      & 4/6 & \underline{59.32} & \underline{96.33} & 38.89 & \underline{24.27} \\
Q-VDiT       & 4/6 & 49.28 & 83.14 & 69.44 & 19.35 \\
TangentQuant & 4/6 & \textbf{61.50} & \textbf{96.89} & \underline{69.94} & \textbf{25.45} \\
\midrule
SmoothQuant  & 4/4 & 37.63 & 91.82 & \underline{91.67} & 6.38 \\
QuaRot       & 4/4 & 47.92 & 76.43 & \textbf{98.61} & 7.75 \\
ViDiT-Q      & 4/4 & \underline{52.55} & 92.99 & 47.22 & 18.34 \\
Q-VDiT       & 4/4 & 40.85 & \underline{93.18} & 40.28 & \underline{19.71} \\
TangentQuant & 4/4 & \textbf{58.24} & \textbf{95.78} & 66.11 & \textbf{22.76} \\
\specialrule{1.2pt}{3pt}{0pt}
\end{tabular}
\caption{
Selected VBench results on Open-Sora 1.0.
The bit-width ``16'' represents FP16 without quantization.
\textbf{Bold}: the best result.
\underline{Underline}: the second-best result.
}
\label{tab:vbench_opensora1}
\end{table}\begin{table}[t]
\centering
\small
\setlength{\tabcolsep}{2.2pt}
\begin{tabular}{lccccc}
\specialrule{1.2pt}{0pt}{3pt}
Method &
\makecell{Bit-width\\(W/A)} &
\makecell{Imaging\\Quality} &
\makecell{Motion\\Smooth.} &
\makecell{Dynamic\\Degree} &
\makecell{Overall\\Consist.} \\
\midrule
-- & 16/16 & 62.73 & 99.20 & 56.94 & 27.62 \\
\midrule
SmoothQuant  & 4/6 & 51.45 & 99.07 & 29.17 & \underline{25.87} \\
QuaRot       & 4/6 & 44.36 & \underline{99.14} & 25.00 & 25.03 \\
ViDiT-Q      & 4/6 & 59.04 & 95.24 & 39.06 & 23.45 \\
Q-VDiT       & 4/6 & \underline{60.64} & 97.18 & \underline{50.00} & 25.64 \\
TangentQuant & 4/6 & \textbf{62.32} & \textbf{99.28} & \textbf{52.17} & \textbf{27.30} \\
\midrule
SmoothQuant  & 4/4 & 34.12 & 97.02 & 27.78 & 8.56 \\
QuaRot       & 4/4 & 38.05 & 97.75 & 24.12 & 8.05 \\
ViDiT-Q      & 4/4 & 56.63 & 95.06 & 35.61 & 23.20 \\
Q-VDiT       & 4/4 & \underline{59.96} & \underline{97.94} & \underline{36.89} & \underline{25.69} \\
TangentQuant & 4/4 & \textbf{60.24} & \textbf{98.09} & \textbf{45.83} & \textbf{26.99} \\
\specialrule{1.2pt}{3pt}{0pt}
\end{tabular}
\caption{
Selected VBench results on Open-Sora 2.0.
}
\label{tab:vbench_opensora2}
\end{table}
\noindent\textbf{VBench evaluation.}
Tables~\ref{tab:vbench_opensora1} and~\ref{tab:vbench_opensora2} compare frame quality, motion magnitude, temporal smoothness, and overall consistency across models and bit-widths. TangentQuant improves temporal coherence while preserving FP16-like motion.

Dynamic Degree must be interpreted together with Motion Smoothness and Overall Consistency, because quantization-induced fluctuations may inflate measured motion without preserving meaningful dynamics. This is evident on Open-Sora 1.0 under W4A4. SmoothQuant and QuaRot achieve Dynamic Degree scores of 91.67 and 98.61, far above the FP16 value of 63.89, while Overall Consistency drops to 6.38 and 7.75. Their inflated motion therefore largely reflects unstable inter-frame variation. TangentQuant instead obtains 66.11 Dynamic Degree, 95.78 Motion Smoothness, and 22.76 Overall Consistency, recovering a more FP16-like balance between motion and coherence.

The same trend holds on Open-Sora 2.0. At both W4A6 and W4A4, TangentQuant achieves the Dynamic Degree closest to FP16 and the highest Motion Smoothness among quantized methods. Under W4A6, its Overall Consistency nearly matches FP16 (27.30 vs.\ 27.62). The gains across factorized spatial--temporal and full 3D attention indicate that tangent preservation generalizes across attention designs.
\begin{table}[t]
\centering
\small
\setlength{\tabcolsep}{2.2pt}
\begin{tabular}{lccccc}
\specialrule{1.2pt}{0pt}{3pt}
Method &
\makecell{Bit\\(W/A)} &
\makecell{FVD-\\FP16 ($\downarrow$)} &
\makecell{CLIPSIM} &
\makecell{VQA-\\Aesthetic} &
\makecell{$\Delta$Flow\\Score ($\downarrow$)} \\
\midrule
-- & 16/16 & 0.0000 & 0.1768 & 66.90 & -- \\
\midrule
SmoothQuant  & 4/6 & 3.4931 & 0.1709 & 48.66 & 45.525 \\
QuaRot       & 4/6 & 2.7352 & 0.1764 & \underline{64.47} & 1.453 \\
ViDiT-Q      & 4/6 & 2.1566 & \underline{0.1786} & 63.75 & 1.294 \\
Q-VDiT       & 4/6 & \underline{1.7806} & 0.1754 & 61.64 & \underline{1.108} \\
TangentQuant & 4/6 & \textbf{1.6553} & \textbf{0.1803} & \textbf{67.80} & \textbf{0.901} \\
\midrule
SmoothQuant  & 4/4 & 5.0016 & 0.1691 & 44.52 & 73.641 \\
QuaRot       & 4/4 & 3.6104 & 0.1742 & 60.57 & \underline{1.259} \\
ViDiT-Q      & 4/4 & 2.9291 & \underline{0.1754} & \underline{60.80} & 1.284 \\
Q-VDiT       & 4/4 & \underline{2.8860} & 0.1704 & 50.28 & 16.672 \\
TangentQuant & 4/4 & \textbf{2.6954} & \textbf{0.1765} & \textbf{64.69} & \textbf{1.100} \\
\specialrule{1.2pt}{3pt}{0pt}
\end{tabular}
\caption{
Selected multi-aspect results on Open-Sora 1.0.
}
\label{tab:multiaspect_opensora1}
\end{table}

\noindent\textbf{Multi-aspect evaluation.}
Table~\ref{tab:multiaspect_opensora1} evaluates FP16-reference fidelity, semantic alignment, perceptual quality, and motion deviation. TangentQuant ranks first among quantized methods on all four metrics under both W4A6 and W4A4.

Under W4A4, it achieves the lowest FVD-FP16 (2.6954) and $\Delta$Flow Score (1.100), together with the highest quantized CLIPSIM (0.1765) and VQA-Aesthetic (64.69). Under W4A6, it further reduces FVD-FP16 to 1.6553 and $\Delta$Flow Score to 0.901, while reaching CLIPSIM 0.1803 and VQA-Aesthetic 67.80. Improved temporal fidelity therefore does not come at the expense of semantic alignment or visual quality, and these results indicate recovery of coherent FP16-like behavior rather than motion amplification or suppression.

\begin{figure}[t]
\centering
\includegraphics[width=\columnwidth]{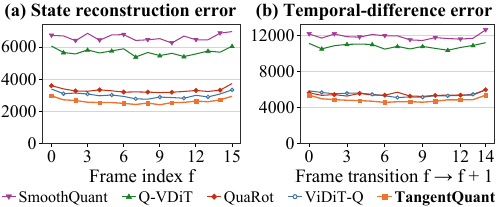}
\caption{
Frame-wise state-reconstruction error $\|\hat{\mathbf{Y}}_f-\mathbf{Y}_f\|_F^2$ (left) and temporal-difference error $\|D\hat{\mathbf{Y}}_f-D\mathbf{Y}_f\|_F^2$ (right) on Open-Sora 1.0 under W4A4. Lower is better.
}
\label{fig:framewise_response_error}
\end{figure}

\begin{figure}[t]
\centering
\includegraphics[width=\columnwidth]{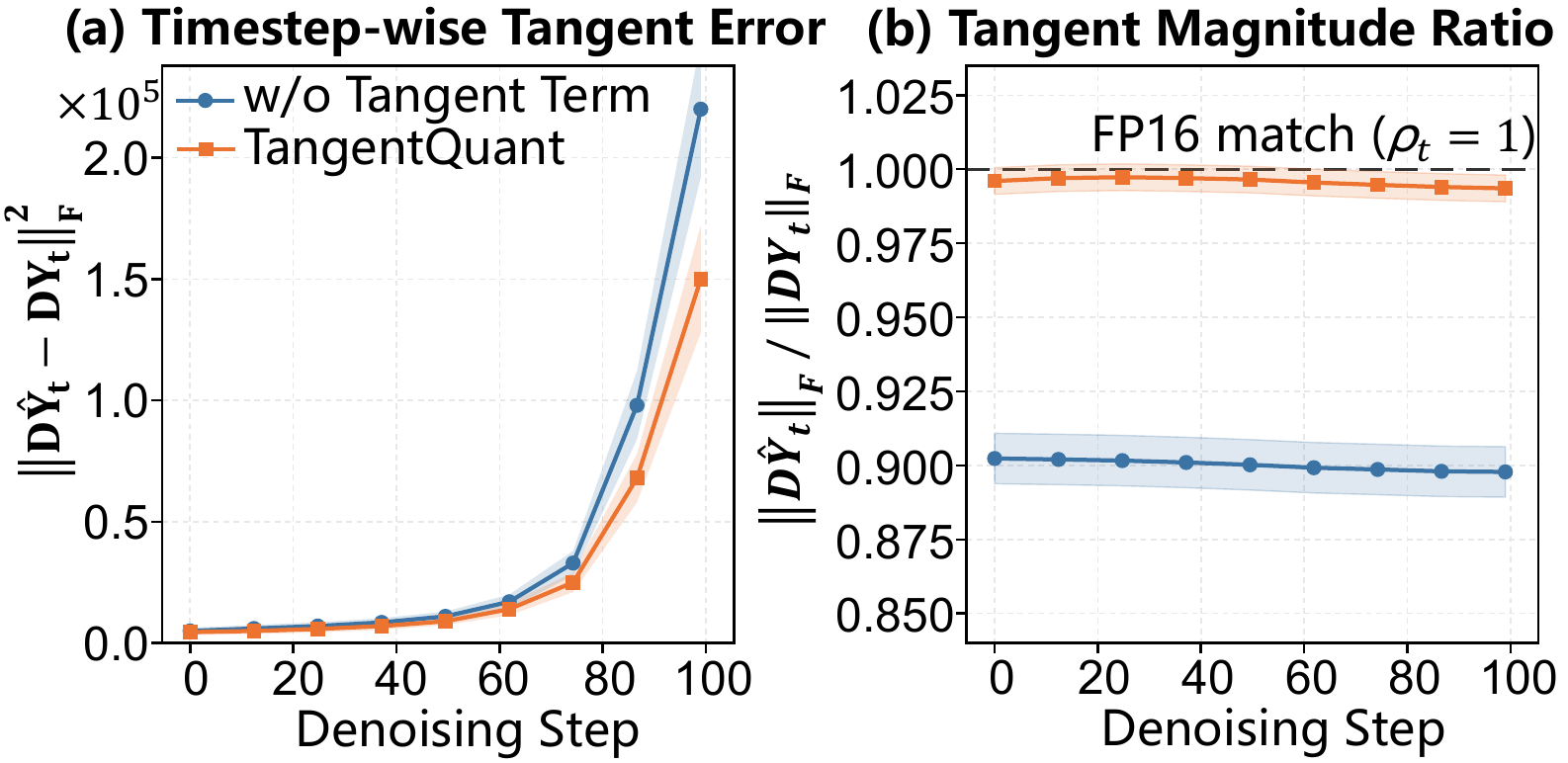}
\caption{
Timestep-wise tangent error $\|D\hat{\mathbf{Y}}_t-D\mathbf{Y}_t\|_F^2$ (left) and tangent magnitude ratio $\rho_t=\|D\hat{\mathbf{Y}}_t\|_F/\|D\mathbf{Y}_t\|_F$ (right) on Open-Sora 1.0 under W4A4.
``w/o Tangent Term'' sets $\lambda_{\mathrm{motion}}=0$ with all other settings fixed. Shaded regions show repeated-test variation, and $\rho_t=1$ denotes FP16 magnitude matching.
}
\label{fig:timestep_tangent_fidelity}
\end{figure}

\noindent\textbf{Direct temporal-tangent fidelity.}
Figures~\ref{fig:framewise_response_error} and~\ref{fig:timestep_tangent_fidelity} directly test the response-space mechanism introduced in our analysis of temporal-tangent distortion. Figure~\ref{fig:framewise_response_error} compares state and temporal-difference errors across frames. TangentQuant achieves the lowest error in both views, showing that temporal-tangent preservation complements pointwise reconstruction.

Figure~\ref{fig:timestep_tangent_fidelity} evaluates the same mechanism across denoising steps using a matched control that removes only the tangent term. TangentQuant consistently lowers temporal-difference error while keeping the tangent magnitude ratio near the FP16 reference of $1$. This rules out trivial smoothing: uniformly shrinking frame-to-frame changes could reduce temporal error, but would drive the ratio below $1$. Instead, TangentQuant preserves teacher-level tangent magnitude while reducing tangent direction and value errors. Repeated-test variation shows the same trend.

\subsection{Qualitative Comparison}
\label{sec:qualitative_comparison}

\begin{figure}[t]
\centering
\includegraphics[width=\columnwidth]{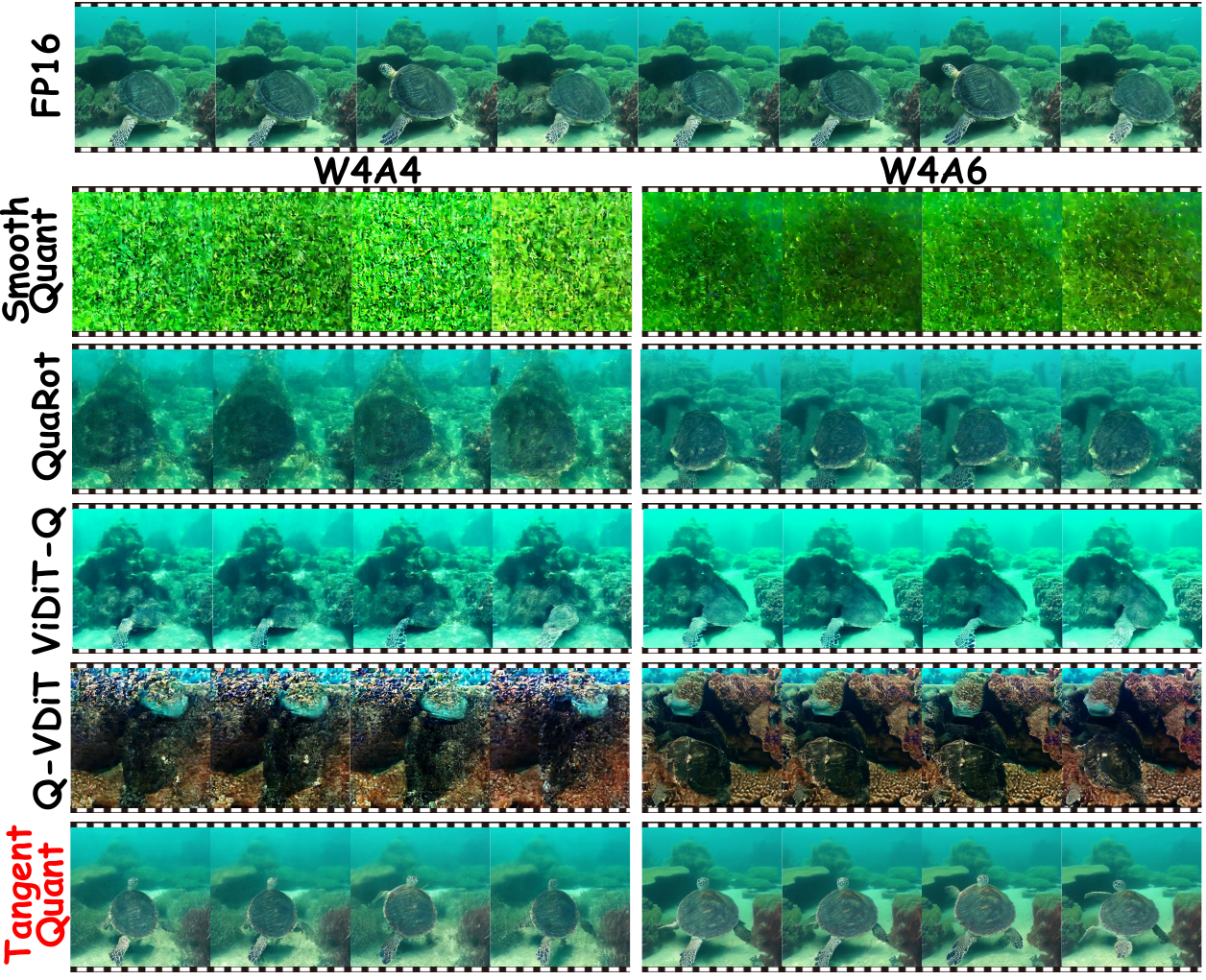}
\caption{
Frames generated with the same prompt, seed, and sampler under different quantization methods.
}
\label{fig:qualitative_comparison}
\end{figure}

Figure~\ref{fig:qualitative_comparison} illustrates the perceptual consequences of the state--dynamics mismatch. Existing PTQ methods often preserve coarse scene semantics but introduce texture collapse, color corruption, structural jitter, or background inconsistency under W4A4. TangentQuant maintains more stable geometry, appearance, and background structure under both W4A4 and W4A6, consistent with its lower temporal-difference errors and stronger consistency scores.

\subsection{Ablation Study}
\label{sec:ablation}

\noindent\textbf{Effect of temporal tangent preservation.}
Table~\ref{tab:lambda_motion} varies the temporal-tangent weight $\lambda_{\mathrm{motion}}$, abbreviated as $\lambda_{\mathrm{m}}$, on Open-Sora 1.0 under W4A4. All tested values substantially improve Imaging Quality, Dynamic Degree, and Overall Consistency over ViDiT-Q, showing that the gains are not tied to a narrowly tuned coefficient.

Larger $\lambda_{\mathrm{m}}$ emphasizes temporal representability, although Motion Smoothness varies non-monotonically. Specifically, $\lambda_{\mathrm{m}}=100$ yields the highest Dynamic Degree and Overall Consistency, whereas $\lambda_{\mathrm{m}}=50$ achieves the best Imaging Quality and Motion Smoothness with near-best dynamics. We therefore use $\lambda_{\mathrm{m}}=50$ as the balanced default.
\begin{table}[t]
\centering
\small
\setlength{\tabcolsep}{2.2pt}
\begin{tabular*}{\columnwidth}{@{\extracolsep{\fill}}lccccc}
\specialrule{1.2pt}{0pt}{3pt}
Method &
\makecell{Bit-width\\(W/A)} &
\makecell{Imaging\\Quality} &
\makecell{Motion\\Smooth.} &
\makecell{Dynamic\\Degree} &
\makecell{Overall\\Consist.} \\
\midrule
ViDiT-Q & 4/4 & 52.55 & \underline{92.99} & 47.22 & 18.34 \\
\midrule
$\lambda_{\mathrm{m}}=25$  & 4/4 & 57.69 & 90.84 & 63.33 & \underline{23.87} \\
$\lambda_{\mathrm{m}}=50$  & 4/4 & \textbf{58.24} & \textbf{95.78} & \underline{66.11} & 22.76 \\
$\lambda_{\mathrm{m}}=100$ & 4/4 & \underline{58.14} & 91.61 & \textbf{66.56} & \textbf{24.99} \\
\specialrule{1.2pt}{3pt}{0pt}
\end{tabular*}
\caption{
Selected results for the temporal-difference weight $\lambda_{\mathrm{motion}}$
on Open-Sora 1.0 under W4A4.
}
\label{tab:lambda_motion}
\end{table}

\noindent\textbf{Effect of Tangent Lattice Construction and Denoising-Guided Projection.}
Table~\ref{tab:component_ablation} independently enables Tangent Lattice Construction (TLC) and Denoising-Guided Projection (DGP). TLC mainly improves Dynamic Degree and Overall Consistency by preserving the lattice resolution needed for adjacent-frame evolution. DGP primarily improves Imaging Quality and Motion Smoothness through full-DiT-guided weight projection, but cannot recover the same consistency gain without TLC. Combining both stages gives the best result in every reported dimension. This supports their division of labor: TLC establishes temporal representability through scale calibration, after which DGP recovers state fidelity on the fixed tangent-aware lattice.
\begin{table}[t]
\centering
\small
\setlength{\tabcolsep}{1.5pt}
\begin{tabular*}{\columnwidth}{@{\extracolsep{\fill}}ccccccc}
\specialrule{1.2pt}{0pt}{3pt}
\multicolumn{2}{c}{Methods}
& \multirow{2}{*}{\makecell[c]{Bit-width\\(W/A)}}
& \multirow{2}{*}{\makecell[c]{Imaging\\Quality}}
& \multirow{2}{*}{\makecell[c]{Motion\\Smooth.}}
& \multirow{2}{*}{\makecell[c]{Dynamic\\Degree}}
& \multirow{2}{*}{\makecell[c]{Overall\\Consist.}} \\
\cmidrule(lr){1-2}
TLC & DGP & & & & & \\
\midrule
& & 16/16 & 63.86 & 95.99 & 63.89 & 26.31 \\
\midrule
& & 4/4 & 55.83 & 94.09 & 65.28 & 21.06 \\
$\checkmark$ & & 4/4 & 56.32 & 94.57 & 65.78 & 21.65 \\
& $\checkmark$ & 4/4 & 57.50 & 94.78 & 65.00 & 21.06 \\
$\checkmark$ & $\checkmark$ & 4/4 & \textbf{58.24} & \textbf{95.78} & \textbf{66.11} & \textbf{22.76} \\
\specialrule{1.2pt}{3pt}{0pt}
\end{tabular*}
\caption{
Selected component-ablation results on Open-Sora 1.0 under W4A4.
TLC denotes Tangent Lattice Construction, and DGP denotes Denoising-Guided Projection.
}
\label{tab:component_ablation}
\end{table}
\subsection{Inference Efficiency and Calibration Cost}
\label{sec:memory_latency}

\noindent\textbf{Hardware inference efficiency.}
Table~\ref{tab:memory_latency} reports hardware-measured model memory and end-to-end generation latency on an NVIDIA H800 GPU. We implement quantized GEMM CUDA kernels and absorb channel-wise scaling factors into preceding operators following SmoothQuant~\citep{xiao2023smoothquant}. Activation quantization and the Hadamard transformation are fused into adjacent LayerNorm, GeLU, and residual operations where applicable, while unsupported or numerically sensitive operators remain in FP16.

Under identical generation settings, W4A4 reduces model memory by $3.68\times$ and achieves a $1.83\times$ end-to-end speedup over FP16. TangentQuant therefore retains the deployment benefits of low-bit inference.
\begin{table}[t]
\centering
\small
\setlength{\tabcolsep}{8pt}
\begin{tabular}{ccc}
\specialrule{1.2pt}{0pt}{3pt}
\makecell{Bit-width\\(W/A)} & \makecell{Memory\\Reduction} & \makecell{Latency\\Speedup} \\
\midrule
16/16 & $1.00\times$ & $1.00\times$ \\
4/4   & $3.68\times$ & $1.83\times$ \\
\specialrule{1.2pt}{3pt}{0pt}
\end{tabular}
\caption{
Model-memory reduction and end-to-end latency speedup under W4A4. Higher is better.
}
\label{tab:memory_latency}
\end{table}

\noindent\textbf{Calibration resource cost.}
Table~\ref{tab:calibration_cost} compares the one-time calibration cost and VQA-Aesthetic quality of ViDiT-Q, Q-VDiT, and TangentQuant under the same calibration-data budget. TangentQuant caches FP16 teacher responses, calibrates scales with TLC, and then optimizes rounding variables with DGP. Caching avoids repeated teacher forward passes, while gradients are required only for scales and rounding variables.

TangentQuant completes calibration in 8.1 GPU-hours, reducing GPU time by 63.3\% relative to ViDiT-Q while achieving the highest VQA-Aesthetic score of 64.69. Its peak memory usage is higher at 34.33 GB, reflecting a time--memory trade-off compatible with single-H800 calibration.

\begin{table}[t]
\centering
\small
\setlength{\tabcolsep}{2.0pt}
\begin{tabular}{lccc}
\specialrule{1.2pt}{0pt}{3pt}
Method &
\makecell{Peak GPU\\Memory (GB)} &
\makecell{GPU Time\\(hours)} &
\makecell{VQA-\\Aesthetic} \\
\midrule
ViDiT-Q      & 20.60 & 22.1 & 60.80 \\
Q-VDiT       & 31.72 & 22.3 & 50.28 \\
TangentQuant & 34.33 & 8.1  & \textbf{64.69} \\
\specialrule{1.2pt}{3pt}{0pt}
\end{tabular}
\caption{
One-time PTQ calibration cost on Open-Sora 1.0 under W4A4.
All methods use the same calibration-data budget.
}
\label{tab:calibration_cost}
\end{table}

\section{Conclusion}

We presented \textbf{TangentQuant}, a dynamics-first PTQ framework that preserves adjacent-frame response differences rather than isolated denoising states. Tangent Lattice Construction uses temporal tangents to calibrate quantization scales, while Denoising-Guided Projection restores state fidelity through full-DiT-guided adaptive rounding on the fixed lattice. Experiments on Open-Sora 1.0 and 2.0 consistently improve generation quality, temporal coherence, and FP16-reference fidelity across spatiotemporal attention designs. Under W4A4, TangentQuant also retains substantial memory savings and hardware-measured inference acceleration. More broadly, these results reveal that accurate state reconstruction alone is insufficient for low-bit video generation, and highlight a general principle for video diffusion quantization: \textbf{preserve dynamics, not just states}.
\section*{Acknowledgments}
This work is supported by the New Generation Artificial Intelligence-National Science and Technology Major Project (2026ZD0126602), the National Natural Science Foundation of China (62576031), the Beijing Natural Science Foundation under Grant 4264125, and the Fundamental Research Funds for the Central Universities \mbox{(FRF-IDRY-25-003)}.

\small
\bibliography{CameraReady2027}

\end{document}